\documentclass{article}

\usepackage[dblblindworkshop, final]{neurips_2026}
\providecommand{\workshoptitle}[1]{}
\workshoptitle{AI-Native Academia}

\usepackage[utf8]{inputenc}
\usepackage[T1]{fontenc}
\usepackage[scale=0.85, lining]{FiraMono}
\usepackage{hyperref}
\usepackage{url}
\usepackage{booktabs}
\usepackage{amsfonts}
\usepackage{microtype}
\usepackage{xcolor}

\hypersetup{colorlinks=true, linkcolor=blue!60!black,
            citecolor=blue!60!black, urlcolor=blue!60!black}
\usepackage{doi}
\usepackage{colortbl}
\usepackage{graphicx}

\newcommand{\rk}{\texttt{refereekit}}
\newcommand{\twolines}[3]{\begin{tabular}[#1]{@{}#2@{}}#3\end{tabular}}

\makeatletter
\renewcommand{\@notice}{}
\newcommand{\noticeatpagefoot}{\@ifundefined{@noticestring}{}{%
  \enlargethispage{2\baselineskip}%
  \@float{noticebox}[!b]\footnotesize\@noticestring\end@float}}
\newcommand{\inlinesubsection}{\@startsection{subsection}{2}{\z@}%
  {1.5ex \@plus 0.5ex \@minus 0.2ex}{-1em}{\normalsize\bf}}
\makeatother

\title{Models Quote, Code Verifies, Humans Judge: \\Lessons for AI-Assisted Peer Review}
\author{Tzu-Chi Yen \\
Inferweave Research \\
Longmont, CO 80501, USA \\
\texttt{tcy@inferweave.com}}

\begin{document}

\maketitle
\begin{abstract}
AI engineering and formal verification share a doctrine: trust a model only where a machine can check it. We test it in AI-assisted peer review, a practice some venues now conditionally allow. In \rk{}, the model answers with page-cited quotations, deterministic scripts check each, and the model drafts the review from verified quotations. Across 100 recent arXiv papers, invented evidence is rare: about 3\% of checked evidence in free-form reviews is not in the paper as quoted, under 1\% with a one-sentence instruction, and almost none in \rk{} drafts. Surprisingly, most failures the checker reported were false alarms: the quotation was on the cited page, but in a form the checker could not match. Venues can integrate quotation checks into review platforms as a guide for chairs. The doctrine holds only as far as its checker does.
\end{abstract}

\section{Introduction}
\begin{figure}[!b]
\centering
% Figure 1 is included as a finished PDF. Its source is not part of this
% upload: its labels are set in Concourse, a licensed font that may not be
% shared and is not covered by this paper's CC BY 4.0 license. The PDF
% embeds the glyphs it uses, so this file compiles without Concourse, but
% the figure cannot be rebuilt from this source.
\includegraphics[alt={Diagram with six numbered steps in three lanes: Referee (human); Model (LLM); Code (no LLM). The referee asks what the paper says about access to its code and data. The model quotes two passages with their pages. Code finds the page 11 quotation and fails the page 3 one. The passing quotation enters the claim pool. The referee recommends minor revision (illustrative only). The model drafts the review from the claim pool.}]{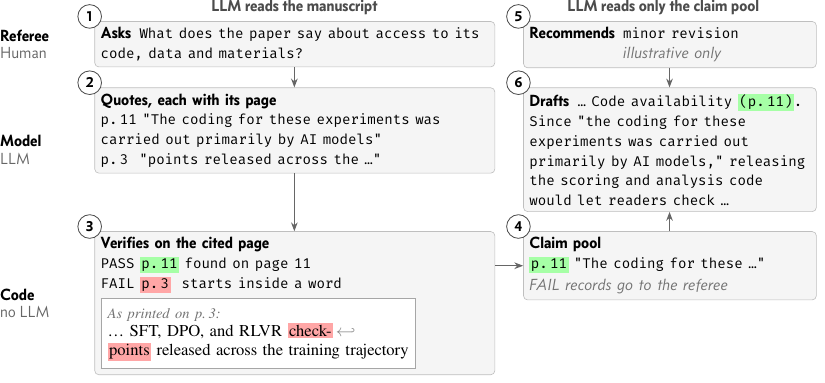}
\caption{A typical session from one subject paper
(\href{https://arxiv.org/abs/2610.31624}{arXiv:2610.31624}), in the order of the circled numbers. The second quotation fails even though
its words are on page~3: it starts inside ``checkpoints'', which the page breaks
across two lines, and our verifier matches only whole words.}
\label{fig:pipeline}
\end{figure}
\noticeatpagefoot
A referee writing with a large language model (LLM) must decide which of its words to trust. An LLM may know a field well enough to judge a paper's merit, but no machine can check that judgment. Quotations are different: code can check whether their words appear on the page. Figure~\ref{fig:pipeline} shows two quotations from one of the model's answers in our experiment. They look equally trustworthy, yet a script can show why one fails.

Within a year of ChatGPT's debut in late 2022, up to an estimated 17\% of review text was substantially model-modified at major AI conferences~\citep{liang2024monitoring}, and assisted reviews tend to score higher \citep{russo2025lottery}. A detector screen of 75{,}800 ICLR~2026 reviews judged 21\% fully machine-generated~\citep{naddaf2025flooded}, a rate that detectors may inflate~\citep{saha2026enforceable}. Likely fabricated references survive review at top venues~\citep{phantomrefs2026}. Venues have varying policies on LLM use~\citep{nahar2025policies, baumann2026stop}\footnote{As of October 2026, \href{https://neurips.cc/Conferences/2026/MainTrackHandbook}{NeurIPS} forbids giving a paper to an outside model and \href{https://cvpr.thecvf.com/Conferences/2026/ReviewerGuidelines}{CVPR} to any model, \href{https://icml.cc/Conferences/2026/LLM-Policy}{ICML} lets some reviewers use a privacy-compliant model to understand a paper but not to judge it, and \href{https://iclr.cc/Conferences/2027/AIPolicyForReviewers}{ICLR} permits disclosed writing help.}, but a policy alone cannot make assisted reviewing credible. Consider a referee who drafts a report with a language model. The referee begins by pasting the manuscript into a chat window, which discloses someone else's unpublished work. The model then writes statements about the paper, and a referee who signs one may record a claim that neither of them would have made alone. Such a false claim arises from the interaction, not from either party alone. It is a {\it co-hallucination}, a case of hallucinating \emph{with} AI \citep{osler2026hallucinating}. The model may even make the recommendation, so that the referee signs a judgment the model made. Our aim is to help venues with each of these problems as assisted reviewing becomes common.

A doctrine now common in AI engineering holds that a model can be trained where a machine can check it~\citep{wei2025asymmetry, karpathy2025verifiability}, and is worth deploying only as far as its output can be verified~\citep{catalini2026economics}. Proof assistants have long worked this way: a small program checks every machine-made proof \citep{barendregt2005challenge}, and people judge whether the theorem states what was meant \citep{pollack1998believe}. The doctrine assumes a checker with little noise. Real verifiers, even deterministic ones~\citep{beyer2022witness}, make errors, and their errors do not simply average out~\citep{cai2025noisy, egashira2026systematic, qwen2026horizon}. Yet nearly every citation verifier measured so far is a language model judging another model \citep{goo2026citation}, not the rule-based check the doctrine recommends. We built that check as strictly as we could~(\S\ref{sec:system}), ran it on reviews of 100 papers, some written in our workflow and some by a model alone, and checked where the quoted words actually are~(\S\ref{sec:measurement}). The model rarely invented evidence. To our surprise, most failures were the verifier's own. We turn this into a taxonomy of verifier failures and two rules for any verifier~(\S\ref{sec:requirements}) and into lessons for venues~(\S\ref{sec:venues}).

\section{The division of labor}
\label{sec:system}
We packaged our verification workflow into \rk{}.\footnote{Available at \url{https://pypi.org/project/refereekit/}.} It verifies four kinds of anchor: a quotation with its page, a bare page, an equation by label and page, and a figure by number. If the quoted words are on the cited page, the anchor gets a \textsc{pass} (which does not imply correctness). If there are no words to check but the cited page exists, it gets a \textsc{flag}. Otherwise, it gets a \textsc{fail}. Quotations under four words also get a \textsc{flag}, since short strings match by accident. Equations get at most a \textsc{flag}, because extracted PDF text doesn't reliably show which number labels which equation. We report every \textsc{flag} to the referee. Before any model is called, each command refuses if the venue's policy table forbids outside models. Every prompt then leaves through one function, which refuses unless the referee has attested the backend's retention terms. %

Once the referee gives a recommendation, a model drafts the review following a style guide. It quotes only from the claim pool and may cite flagged quotations but not quote them. The verifier then rechecks the draft's anchors and lists any failures for the referee. Unlike systems that write the review on their own~\citep{reviewgrounder2026} or judge the paper's claims themselves~\citep{factreview2026}, \rk{} leaves the judgment to the referee and drafts only from verified quotations. Nor does it study reviews, as review corpora and benchmarks do~\citep{peerread2018, asapreview2021, nlpeer2022}.

\section{The experiment}
\label{sec:measurement}
To measure what the verifiers catch, we compared three conditions, all using Claude Opus~5.5 at its high effort setting. In {\it Condition~A}, \rk{} runs without human input, using a fixed, neutral recommendation and nine fixed questions on the paper's claims, evidence, methods, and prior work, answered as structured evidence records, each naming its page. {\it Condition~B}, the free-form workflow \rk{} replaces, is a single request to ``write a complete referee report'' that already asks for quotations and page citations. {\it Condition~C}, registered before the run, adds one sentence to that request: name the page in the same sentence as each quotation, copy the words exactly, and give page and equation numbers only for this manuscript. Conditions~B and~C thus differ only in that sentence; A and~C differ in too many ways to compare directly. We scored every anchor in all three conditions with the same verifier code. Our script then searched the whole paper for the words of each failure (Table~\ref{tab:results}).

We evaluate on 100 recent arXiv submissions, 25 from each of four categories chosen to vary in quoting conventions and equation density: \texttt{cs.LG}, the AI researchers' own field; \texttt{stat.ME} and \texttt{cond-mat.stat-mech}, where equations carry as much of the argument as prose; and \texttt{q-bio.PE}, mostly narrative with few equations. Before choosing any paper, we registered the selection rule: the 25 most recent submissions per primary category, filtered only by age and length. All papers postdate Claude Opus~5.5's release, so the model could not have memorized them.

\begin{table}[t]
  \centering
  \caption{Anchors in Opus's reviews of arXiv papers, scored by our verifier (\S\ref{sec:system}). A second script sorted each \textsc{fail} by where the quoted words are: on the cited page in another form, such as symbols, line breaks or math written differently (the verifier's); on another page, or not in the paper as quoted (the model's); or not placed, for figure references and quotations too short to locate. Set aside, unchecked and not counted: quotations
  and equations cited without a single page.}
  \label{tab:results}
  \footnotesize
  \setlength{\tabcolsep}{3.5pt}
  \begin{tabular}{lrrrrrrrrrr}
    \toprule
    & & & & & \multicolumn{4}{c}{\textsc{fail}, by where the quoted words are} & \multicolumn{2}{c}{set aside} \\
    \cmidrule(lr){6-9}\cmidrule(lr){10-11}
    & & & & & \multicolumn{1}{c}{the verifier's} & \multicolumn{2}{c}{the model's} & & & \\
    \cmidrule(lr){6-6}\cmidrule(lr){7-8}
    Condition & Anchors & \textsc{pass} & \textsc{flag} & \textsc{fail} & \twolines{b}{r}{cited page,\\other form} & \twolines{b}{r}{another\\page} & \twolines{b}{r}{not in\\the paper} & \twolines{b}{r}{not\\placed} & quotations & equations \\
    \midrule
    A: answers & 22{,}803 & 18{,}221 & 4{,}458 & 124 & 78 & 7 & 0 & 39 & 0 & 0 \\
    \rowcolor{black!12}
    A: drafts & 7{,}242 & 4{,}638 & 2{,}548 & 56 & 31 & 7 & 18 & 0 & 733 & 6 \\
    B: free-form & 3{,}659 & 1{,}705 & 1{,}409 & 545 & 341 & 47 & 122 & 35 & 1{,}852 & 930 \\
    C: B + instruction & 3{,}935 & 2{,}679 & 1{,}161 & 95 & 50 & 12 & 25 & 8 & 985 & 971 \\
    \bottomrule
  \end{tabular}
\end{table}

\inlinesubsection{The model rarely invents evidence.}
\label{sec:invented}
\looseness=-1 Following each failure back into the paper, we found that the model never cited a page the paper doesn't have, and that most failing quotations were real words from the paper, on another page or on the cited page in a form our verifier could not match. That last kind, the verifier's own failures, makes up 61\% of all failures (Table~\ref{tab:results}). Content not in the paper as quoted is rare, even in the free-form review (3.3\% of its anchors). The drafts almost never change the paper's words. The few changes are small edits, and our verifier listed every one, apart from quotations that named no page and so went unchecked.

What does change the failure rate (Table~\ref{tab:results}) is how the model is asked. The answers of Condition~A fail least of all. The free-form review of Condition~B fails at 14.9\%, and the single added sentence of Condition~C brings that down to 2.4\%, lowering it in nine papers out of ten. Prior work also finds that prompts change how much a model quotes and fabricates \citep{weller2024according, citeaudit2026}.

\inlinesubsection{Deterministic verifiers can co-hallucinate.}
\label{sec:cohallucination}
\looseness=-1 If a verifier isn't designed carefully, it can introduce false claims of its own. Consider a quotation whose sentence names no page. Because a checker needs a page, a natural rule we can devise is to borrow one from a neighboring sentence. The model supplies a true quotation without a page, and the rule supplies one the model didn't claim. Together they make a false claim that neither made alone. This is co-hallucination, with the code as one of the two parties. An earlier version of our verifier had this problem. Now it sets the quotation aside, unchecked, when the sentence names no single page, rather than supplying one via an unsound inference step.

\inlinesubsection{How reliable are these results?}
\label{sec:reliability}
\looseness=-1 We tested the attribution in Table~\ref{tab:results} with a consensus vote of three LLMs (Anthropic's Sonnet~5.5, Opus~5.5, which also wrote the reviews, and Fable~5.1) on every failure, in separate calls, blind to the script's attribution. The models agreed with nearly every failure our script attributed to the verifier, and moved almost half of the rest to the verifier, about half of them failures the script couldn't place, which raises the verifier's share from 61\% to 75\%. So our script, if anything, overstates the model's share.

A much smaller model (4-bit Qwen3.8-27B) also rarely invented evidence on the 99 papers fitting its context window (4.9\% of free-form anchors, 1.4\% with the instruction, none in drafts), and the verifier's own failures were again the most common (46\% {\it vs.}\ Opus's 61\%). Our single-run results may not replicate or extend to other models. We also fixed the recommendation in Condition~A, so we have not tested whether referees accept what a model proposes.

\section{A taxonomy of verifier failures}
\label{sec:requirements}

Any verifier that turns a rich source into a checkable form can fail in three stages: \emph{extraction}, where it cannot read part of the source (ours skips equation labels, \S\ref{sec:system}); \emph{normalization}, where conversion changes the text so quotations no longer match (\S\ref{sec:invented}, Figure~\ref{fig:pipeline}); and \emph{inference}, where a rule supplies what the input did not state, inducing co-hallucinations (\S\ref{sec:cohallucination}). Systems with correctness proofs fail at these stages too: random testing found CompCert, a C compiler with such a proof, miscompiling only in its unproven front end \citep{yang2011csmith}, and Lean, a proof checker, accepted lemmas an AI had altered while translating a Navier--Stokes paper \citep{bastounis2026navier}. A verifier must be tested at each stage before its verdicts reach a review.

Another limitation of our verifier is that it cannot confirm a paraphrase. We could use a second language model, but its judgment would itself need checking. When our three models (\S\ref{sec:reliability}) judged whether quotations found nowhere in the paper were accurate paraphrases, they disagreed on 18\% of them. Thus true claims can stay unconfirmed. To provide context in the above gray areas, we suggest two rules for any peer-review verifier.

\emph{State a reason for every verdict.} Failures differ in how much they matter. The most serious are quotations whose words, as quoted, are not in the paper. Less serious are quotations whose words are in the paper exactly as quoted, but on another page, or cut inside a word at a line break (Figure~\ref{fig:pipeline}). Least serious are figure and equation labels the verifier couldn't find in the PDF's text, since the paper may still have them. A verifier should give each failure a reason from a fixed list, ordered by how much it could matter.

\emph{Report every omission as an omission.}
Reviews often quote words without naming a single page (Table~\ref{tab:results}). Supplying one can create a new inference problem~(\S\ref{sec:cohallucination}). Reference checkers face the same choice with more at stake. For example, \citet{iclr2026retrospective} checked every submission's references against several databases and desk-rejected papers citing works that don't exist, after people checked each flag, since the checker also flagged real ones. Databases can lack some real papers, so a ``not found'' should be reported as unverified, leaving a human to judge~\citep{hallmark2026, phantomrefs2026}.

\section{Lessons for a venue}
\label{sec:venues}
Should venues permit AI-assisted review at all? The question remains open~\citep{zou2024responsibly, baumann2026stop}. Our experiment suggests something narrower. In Condition~C, one added sentence cut most failures (\S\ref{sec:invented}), but only the verifier showed which remained. Whatever a venue decides, an instruction can reduce errors, but only a verifier can reveal them.

In this paper, we studied only model-written reviews. Still, a review platform can run a verifier on reviews written by people. It checks what the referee quotes in double quotation marks, so referees must be asked to quote this way. A failed quotation tells the chair where to read, and its reason says how serious the failure is. Unlike an AI-text detector, it does not accuse the referee of using AI~\citep{saha2026enforceable}. Of course, the venue should also audit false alarms, which were the most common failure in our experiment.

Venues state differing AI-use policies in prose~\citep{nahar2025policies, baumann2026stop}. Rules like NeurIPS's ban on giving submissions to outside models could instead be entries in a machine-readable table that tools read before acting, as coding agents read AGENTS.md~\citep{agentsmd}. A venue can then require permitted tools to respect the table, quote only verified words, and follow the two rules of~\S\ref{sec:requirements}, turning prose into machine-readable rules. What machines cannot check stays with people. A journal of formalized mathematics calls checking formal statements against informal ones an ``inherently human part of reviewing''~\citep{afm2026aims}.

\begin{ack}
I thank Jordan Michael Smith (Denver, Colorado) for helpful discussions on verifiability in language models. Anthropic provided model access through its Claude Startups program but had no other role in this work. Claude Opus~5.5 planned the software. Both it and a 4-bit Qwen3.8-27B wrote the code. I reviewed the results and am responsible for all content.
\end{ack}

\bibliographystyle{plainnat}
\bibliography{references}

\end{document}